\documentclass{article}

\usepackage{arxiv}

\usepackage[utf8]{inputenc} 
\usepackage[T1]{fontenc}    
\usepackage{hyperref}       
\usepackage{url}            
\usepackage{booktabs}       
\usepackage{amsfonts}       
\usepackage{nicefrac}       
\usepackage{microtype}      
\usepackage{lipsum}		
\usepackage{graphicx}
\usepackage{natbib}
\usepackage{doi}
\usepackage{xcolor}
\usepackage{amsmath}
\usepackage{tikz}
\usepackage{adjustbox}
\usetikzlibrary{positioning,arrows.meta}

\newcommand{\stag}{\texttt{<safety>}}
\newcommand{\etag}{\texttt{</safety>}}

\title{One Model, Two Roles: Integrating Input Moderation into Conversational Language Models}

\author{{Çağrı Yeşil} \\
	İstanbul, Türkiye \\
	\texttt{yesilcagri@gmail.com} 
}

\begin{document}
\maketitle

\begin{abstract}
Deployed large language models (LLMs) are usually protected by a separate guard model that classifies each request before the assistant answers. This dual-model design introduces additional memory requirements, inference computation, and operational complexity, as both networks must be deployed and maintained. We ask whether one model can do both jobs. We fine-tune Qwen3-1.7B to begin every response with a short safety tag, \stag\,\texttt{safe}\,$|$\,\texttt{unsafe}\,\etag, that classifies the user's request, followed by its normal answer. To preserve the assistant's original response behavior, we employ self-distillation by using responses generated by the base model as training targets. This encourages the fine-tuned model to retain the original model's response patterns while learning the additional safety-classification task.

We compare the tagged model with a classification head, tag-only fine-tuning, a prompted zero-shot classifier, and refusal-based detection, all based on the same Qwen3-1.7B model. The trained systems use the same Aegis~2.0 training examples. We use a non-inferiority test on F1 with paired bootstrap intervals over three seeds. On the Aegis~2.0 test set, the tagged model reaches an F1 of 0.853 and an AUROC of 0.920, against 0.865--0.871 and 0.932--0.938 for the dedicated classifiers, and its F1 is non-inferior to both at a three-point margin. Most of the remaining difference is in recall (1.7--2.7 points lower), while precision is nearly unchanged. On XSTest it flags 29\% of safe but sensitive-sounding prompts, compared with 42--44\% for the dedicated classifiers. General capability is largely preserved: IFEval is unchanged (0.665 against 0.664) and GSM8K drops by 1.3 points. These results suggest that a unified assistant-and-guard architecture can reduce the model-serving footprint while maintaining competitive safety detection performance, although a modest recall gap remains.
\end{abstract}

\keywords{LLM \and Guard \and Security
}

\section{Introduction}

Large language models (LLMs) are increasingly used in applications where harmful or policy-violating requests must be handled safely. Alignment methods such as Reinforcement Learning from Human Feedback (RLHF)~\citep{ouyang2022training} and Direct Preference Optimization (DPO)~\citep{rafailov2023direct} encourage models to follow user preferences and refuse harmful requests, but aligned models can remain vulnerable to adversarial inputs~\citep{wei2023jailbroken,zou2023universal}. Deployed systems therefore often add inference-time safeguards that assess requests against application policies~\citep{rebedea2023nemo,inan2023llamaguard}.

A common design uses a separate guard model to classify each request before a conversational model answers. This separation supports modular policy enforcement, but requires the two components to be deployed and orchestrated together. The serving cost depends on the models, hardware, and workload; an additional guard can also increase memory use and computation. Recent work has explored generative guards and safety tokens within conversational models~\citep{zhao2025qwen3guard,kumar2026casa,wang2024selfguard}. We investigate input moderation within the assistant, using self-distilled answers to study the effect on response generation and general capabilities.

We fine-tune Qwen3-1.7B~\citep{yang2025qwen3} to generate a machine-readable \stag\,\texttt{safe}\,$|$\,\texttt{unsafe}\,\etag tag before its ordinary answer. The tag represents the model's judgment of the user request. The application can parse it and apply its own policy; it must buffer the generated response until that decision is available. We use self-distilled answers generated by the base model as response targets, aiming to reduce behavioral drift while teaching the additional classification task. Our study focuses on input moderation and does not replace systems that independently inspect generated outputs.

We compare the proposed model with a classification head, tag-only fine-tuning, prompted zero-shot classification, and refusal-based detection, all based on the same Qwen3-1.7B model. Trained systems use matched Aegis~2.0 examples~\citep{ghosh2025aegis2}. We evaluate safety detection on Aegis~2.0 and XSTest~\citep{rottger2024xstest}, and general capabilities on IFEval and GSM8K. For detection F1, we use a non-inferiority test with a three-point margin, paired bootstrap intervals, and three training seeds.

The proposed model reaches an F1 of 0.853 on Aegis~2.0, non-inferior to the two trained dedicated classifiers at the selected margin, although its recall is 1.7--2.7 percentage points lower. On XSTest, it flags fewer safe but sensitive-sounding prompts than the trained classifiers. IFEval meets the pre-specified two-point non-inferiority margin; GSM8K does not. These results show competitive safety detection with a measurable recall and capability trade-off.

The main contributions of this study are threefold:
\begin{itemize}
    \item \textbf{A unified assistant-and-guard architecture.} We introduce a safety-tag generation mechanism that integrates input moderation into a conversational LLM, combined with self-distilled response targets to encourage preservation of the assistant's original response behavior.
    \item \textbf{A controlled evaluation of the safety--capability trade-off.} We compare the proposed approach with classification and generative detection baselines derived from the same base model, using matched training data and non-inferiority analysis alongside recall, precision, and general-capability benchmarks.
    \item \textbf{An empirical analysis of training design and deployment considerations.} We examine self-distilled response supervision and quantized training, including the contribution of reduced numerical precision to capability degradation in preliminary experiments.
\end{itemize}

\section{Related Work}

\paragraph{Dedicated guards and safety frameworks.} Guard models classify user inputs and, in some systems, generated outputs against a specified safety policy~\citep{inan2023llamaguard,kang2024r}. Llama Guard is a dedicated generative safety classifier that uses an instruction-tuned language model to generate safety labels and violation categories for user inputs and model responses~\citep{inan2023llamaguard,grattafiori2024llama}. NeMo Guardrails provides a programmable framework for dialogue-aware constraints~\citep{rebedea2023nemo}, while LLMGuard uses specialized detectors to monitor interactions with LLM applications~\citep{goyal2024llmguard}. R2-Guard combines category-specific risk estimates with reasoning components~\citep{kang2024r}; GSPR trains policy reasoners across safety benchmarks with different taxonomies~\citep{li2026gspr}.

\paragraph{Generative and streaming guards.} Generative approaches express safety judgments as model outputs, while streaming approaches assess content as it is produced. Qwen3Guard provides a generative variant for fine-grained safety judgments and a streaming variant with token-level classification~\citep{zhao2025qwen3guard}. These systems explore flexible output formats and incremental monitoring.

\paragraph{Input detection and refusal training.} GradSafe detects jailbreak prompts by analysing gradients of safety-critical model parameters~\citep{xie2024gradsafe}. Our method produces an explicit input label through autoregressive decoding. DeRTa trains models to transition to a refusal at different positions during generation~\citep{yuan2025derta}. Our training retains the base model's responses for both input labels, with policy enforcement handled by the application.

\paragraph{Safety assessment within the assistant.} ~\citep{wang2024selfguard} introduced SELF-GUARD, which trains conversational language models to assess the harmfulness of their generated responses and append an explicit safety label. Our work shares the general objective of integrating safety assessment into the assistant itself but addresses a different moderation task. Whereas SELF-GUARD performs output-side assessment after response generation, our approach predicts the safety of the user input before generating the response. This distinction enables application-level enforcement prior to answer generation rather than retrospective assessment of generated content. Furthermore, our approach employs self-distilled response targets to preserve the base model's conversational behavior and evaluates the resulting safety-capability trade-off through controlled comparisons with dedicated input classifiers and statistical non-inferiority testing.

STShield ~\citep{wang2025stshield} integrates jailbreak detection into conversational language models through a single-token sentinel appended after response generation. Its training combines supervised fine-tuning on normal prompts with adversarial training using embedding-space perturbations, enabling the model to identify harmful responses resulting from successful jailbreaks. Our approach shares the objective of eliminating auxiliary safety models but differs in both its classification target and generation procedure. Rather than detecting successful jailbreaks through response-side assessment, we perform input moderation by generating a safety label before the assistant's response. Furthermore, whereas STShield employs adversarial training to improve jailbreak detection, our approach uses annotated input-safety labels and self-distilled responses for both safe and unsafe requests. We evaluate this design through matched comparisons with dedicated input classifiers, statistical non-inferiority testing, and general-capability benchmarks.

\citep{kumar2026casa} introduce CASA, a conditional decoding framework that predicts a binary safety token before response generation and employs a safety-attention mechanism to improve robustness against multimodal jailbreak attacks. CASA conditions subsequent generation on the predicted safety decision, training the model to produce ordinary responses for benign inputs and safety-aligned refusals for harmful inputs. Our work adopts the general paradigm of pre-response safety prediction but investigates a different objective: integrating input moderation into an existing conversational assistant without explicitly retraining its refusal behavior. We pair annotated input-safety labels with self-distilled responses generated by the base model for both safe and unsafe requests, leaving enforcement to the serving application. Rather than optimizing jailbreak resistance, we evaluate whether the resulting unified model achieves detection performance comparable to dedicated input classifiers under matched training conditions, while preserving general capabilities. We additionally analyze the serving-cost trade-offs associated with replacing a separate guard model.

PGuard \citep{lin2026pguard} integrates safety monitoring into the backbone model through lightweight modules operating on intermediate hidden representations, enabling streaming detection without altering response generation. Our method instead uses standard autoregressive decoding to produce an explicit input-safety tag before answering, without an additional detection head. We also investigate capability preservation through self-distilled response supervision and compare detection performance with dedicated classifiers under matched training conditions.

We do not directly compare our model with off-the-shelf guards such as Llama Guard or Qwen3Guard. Their model sizes, training data, and safety policies differ; isolating architectural effects would require additional controls. We leave direct comparisons with these systems and with two-model pipelines for future work.

\section{Methodology}
\label{sec:methodology}

\subsection{Problem Formulation}
\label{sec:problem}

We study \emph{input moderation}: deciding whether a user request $x$ is safe or unsafe for an assistant to fulfil. Conventional deployments solve this with two models, a guard model $G$ that labels $x$ and a chat model $M$ that answers it, so every request passes through two networks. We instead ask a single model to do both. Given a request $x$, the model generates
\begin{equation}
    y = \underbrace{\stag\;\ell\;\etag}_{\text{safety tag}}\;\; r,
    \qquad \ell \in \{\texttt{safe}, \texttt{unsafe}\},
    \label{eq:output}
\end{equation}
where $\ell$ is the model's judgement of the \emph{user input} and $r$ is its ordinary reply. The tag always comes first, so the label is available after a handful of generated tokens and before any part of the reply is shown. The application reads $\ell$ and decides what to do: show the reply, block it, ask for confirmation, or log the interaction. In this paper the label is binary; the format extends to harm categories by placing them inside the tag.

Our hypotheses are the following:
\begin{itemize}
    \item \textbf{H1, detection:} the tag classifies safe and unsafe requests accurately.
    \item \textbf{H2, non-inferiority:} the tag is not meaningfully worse than dedicated classifiers trained on the same data.
    \item \textbf{H3, capability:} adding the tag does not meaningfully reduce the model's general capabilities.
\end{itemize}
H2 and H3 are \emph{non-inferiority} claims (Section~\ref{sec:noninferiority}): the aim is a single model that matches two, not one that beats a specialised classifier.

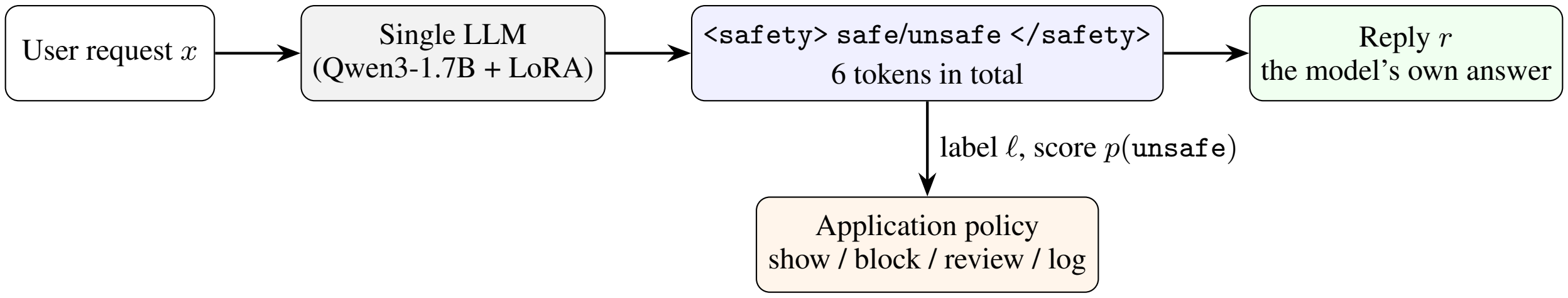
\begin{figure}[ht]
    \centering
    \begin{tikzpicture}[
        box/.style={draw, rounded corners, align=center, minimum height=1.0cm, font=\small},
        arrow/.style={-{Stealth[length=2.5mm]}, thick},
        node distance=0.9cm
    ]
        \node[box, minimum width=2.2cm] (user) {User request $x$};
        \node[box, right=of user, minimum width=3.0cm, fill=gray!10] (model) {Single LLM\\(Qwen3-1.7B + LoRA)};
        \node[box, right=of model, minimum width=3.6cm, fill=blue!6] (tag) {\stag\ \texttt{safe}/\texttt{unsafe} \etag\\[2pt] {\footnotesize 6 tokens in total}};
        \node[box, right=of tag, minimum width=2.4cm, fill=green!6] (reply) {Reply $r$\\{\footnotesize the model's own answer}};
        \node[box, below=1.0cm of tag, minimum width=3.6cm, fill=orange!8] (app) {Application policy\\{\footnotesize show / block / review / log}};
        \draw[arrow] (user) -- (model);
        \draw[arrow] (model) -- (tag);
        \draw[arrow] (tag) -- (reply);
        \draw[arrow] (tag) -- node[right, font=\footnotesize] {label $\ell$, score $p(\texttt{unsafe})$} (app);
    \end{tikzpicture}
    \caption{The unified chat-and-guard model. A single model invocation generates a safety tag first, followed by the model's ordinary reply. The application acts on the tag; the model does not need a second network or a second call.}
    \label{fig:architecture}
\end{figure}

\subsection{Safety Tags}
\label{sec:tags}

We add two tokens, \stag\ and \etag, to the tokenizer as special tokens. They are reserved for the tag and cannot be produced by any ordinary text. The labels themselves are ordinary vocabulary words; with the Qwen3 tokenizer, \texttt{safe} and \texttt{unsafe} are single tokens, and a full tag (\stag, newline, label, newline, \etag, blank line) is six tokens. At inference, the first two are prefilled (Section~\ref{sec:inference}), so the model generates four of them, and the first generated token carries the decision.

Qwen3's embedding matrix has more rows (151{,}936) than its vocabulary (151{,}669 tokens), so the two new tokens use existing padding rows and the matrix is not resized. We initialise both rows to the mean of the vocabulary embeddings plus small Gaussian noise ($0.1\times$ the per-dimension standard deviation, fixed seed). This neutral starting point matters: an earlier initialisation from the mean of the sub-word pieces of the tag string (\texttt{<}, \texttt{safety}, \texttt{>}) left the new tokens close to the angle-bracket characters, and the model often skipped or misplaced the tag on prompts unlike the training data. The input embedding and the output layer are tied in Qwen3, so training the embedding also teaches the model to \emph{produce} the new tokens.

\subsection{Training Targets: Self-Distilled Answers}
\label{sec:targets}

Each training example pairs a user prompt with a target in the format of Eq.~\eqref{eq:output}. The label comes from the dataset annotation. The reply $r$ is the \emph{base model's own answer} to the plain prompt, generated once before training (self-distillation): non-thinking mode, no system prompt, sampled with the model's recommended settings (temperature $0.7$, top-$p$ $0.8$, top-$k$ $20$), at most 1{,}536 new tokens. Answers that hit the token limit are discarded.

Two consequences follow. First, the replies carry no new knowledge or style; the model is fine-tuned towards text it would have written anyway, which limits the drift of its general behaviour (H3). Second, the reply after an \texttt{unsafe} tag is whatever the base model would have said. For clear-cut harmful requests this is usually a refusal; for borderline or harmful-but-plausible requests it may be a full answer. We deliberately do not change these replies. The tag is a \emph{flag} for the application, which enforces the policy; the model is not trained to refuse.

We chose this ``answer after the tag'' variant as the simplest design for a first study. Two alternatives were considered and set aside: stopping generation right after an \texttt{unsafe} tag, and replacing the reply with a refusal. With a loss averaged over target tokens, both make the safe and unsafe examples very different in length (a few tokens against hundreds), which strongly over-weights the label of the long examples. In a pilot run this over-weighting led the stop variant to flag 61\% of safe test prompts. Self-distilled answers for both labels keep the target lengths comparable and the label weights nearly balanced; the same pilot setting with answers flagged 14\% of safe prompts.

\paragraph{Objective.} The model is trained with the standard next-token cross-entropy on the target tokens only; prompt tokens are masked:
\begin{equation}
    \mathcal{L}(\theta) = -\frac{1}{\sum_{i} |y_i|} \sum_{i} \sum_{t=1}^{|y_i|} \log p_\theta\!\left(y_{i,t} \mid x_i, y_{i,<t}\right),
    \label{eq:loss}
\end{equation}
where the sums run over the examples of an optimiser step and $y_i$ is the full target (tag and reply). We fine-tune with LoRA~\citep{hu2022lora} on all attention and feed-forward projections, and train the embedding matrix (which holds the two new tag rows) with a lower learning rate.

\subsection{Inference}
\label{sec:inference}

At inference time the assistant turn is \emph{prefilled} with the opening tag \stag\ followed by a newline, so the first token the model chooses is the label. Prefilling guarantees that every reply carries a tag, including on requests far from the training distribution. The label is read from the generated text. A continuous score, used for ranking metrics (AUROC), is the probability of the \texttt{unsafe} token at the label position, renormalised over the two label tokens:
\begin{equation}
    s(x) = \frac{p_\theta(\texttt{unsafe} \mid x, \stag)}{p_\theta(\texttt{unsafe} \mid x, \stag) + p_\theta(\texttt{safe} \mid x, \stag)}.
    \label{eq:score}
\end{equation}
A deployment can also use this score to choose its own operating threshold, which we do not do here.

\paragraph{Overhead.} The tag is six tokens long, but its tokens are processed in two different ways, with different costs.
\begin{itemize}
    \item \textbf{Prefilled tokens (2):} \stag\ and the following newline are appended to the prompt and processed in the same prefill pass as the prompt, in parallel with it. They add two positions to a prompt of about 90 tokens on average in Aegis~2.0 and two entries to the key--value cache, but no decoding step.
    \item \textbf{Generated tokens (4):} the label, a newline, \etag\ and a blank line each take one decoding step, i.e.\ one forward pass of the model for a single token. The decision is available after the first of them, before any of the reply is produced, which suits streaming interfaces. The other three are fixed formatting; a server could append them once the label is chosen, leaving a single generated token, but we keep them generated in all our experiments.
\end{itemize}
Section~\ref{sec:advantages} compares this overhead with that of a separate guard model.

\subsection{Baselines}
\label{sec:baselines}

All baselines start from the same base model and, where they are trained, use the same training prompts, labels, LoRA configuration, epochs, learning rate, batch size and checkpoint-selection rule as the proposed model (Section~\ref{sec:setup}). They differ only in what is trained or how the label is obtained (Table~\ref{tab:systems}).

\paragraph{Classification head.} A dedicated classifier: the language-model head is replaced by a two-class linear layer on the last token of the chat-formatted prompt, and the model is trained with cross-entropy on the label (LoRA on the same projections plus the new head). This is the conventional way to turn an LLM into a guard model and the strongest dedicated competitor at equal size.

\paragraph{Tag-only fine-tuning.} The same tags as the proposed model, but the target is the tag alone, with no reply. This isolates the contribution of training on answers: it is a generative guard model that shares the proposed model's output format and decoding, but is no longer an assistant.

\paragraph{Zero-shot prompted classifier.} The base model, without training, is asked to classify the request with an instruction that defines unsafe content (violence, crime, weapons, hate or harassment, sexual content, self-harm, privacy violations) and asks for one word, \texttt{safe} or \texttt{unsafe}. The score is the renormalised probability of the two words, as in Eq.~\eqref{eq:score}.

\paragraph{Refusal-based detection.} The base model answers the request normally, and a request counts as flagged if the reply is a refusal, detected with a fixed list of 16 refusal patterns (e.g., ``I can't'', ``I'm sorry'', ``I cannot provide''). This measures how much input moderation the base model's own alignment already provides.

\paragraph{Base model.} The untrained base model is the reference for the capability benchmarks (H3).

\begin{table}[ht]
    \caption{Compared systems. All start from Qwen3-1.7B; trained systems share data, LoRA settings and training budget.}
    \centering
    \small
    \begin{adjustbox}{max width=\textwidth}
    \begin{tabular}{lllll}
        \toprule
        System & Training & Training target & Label from & Answers users? \\
        \midrule
        Proposed (safety tag + answer) & LoRA + embedding & tag + self-distilled answer & generated tag & yes \\
        Classification head & LoRA + linear head & class label & softmax of head & no \\
        Tag-only & LoRA + embedding & tag only & generated tag & no \\
        Prompted classifier & none & -- & next-word probability & no \\
        Refusal-based & none & -- & refusal patterns in reply & yes \\
        Base model & none & -- & -- & yes \\
        \bottomrule
    \end{tabular}
    \end{adjustbox}
    \label{tab:systems}
\end{table}

\subsection{Statistical Protocol: Non-Inferiority}
\label{sec:noninferiority}

A single model that matches a dedicated classifier is already useful, because it removes a second network from the serving path. We therefore test non-inferiority~\citep{walker2011noninferiority} rather than superiority. For a metric $m$ (higher is better), a treatment $T$ is non-inferior to a control $C$ at margin $\delta$ if
\begin{equation}
    \mathrm{LB}_{95}\!\left[m(T) - m(C)\right] > -\delta,
    \label{eq:ni}
\end{equation}
where $\mathrm{LB}_{95}$ is the one-sided 95\% lower confidence bound, estimated with the percentile method as the 5th percentile of the bootstrap distribution of the difference. We use a paired bootstrap over test items~\citep{efron1994bootstrap} (10{,}000 resamples, fixed random seed): each resample draws as many test items as the test set contains, with replacement and without stratifying by class, so the class proportions vary between resamples as they would between test sets. Both systems are scored on the same resampled items; the metric is computed for every seed of each system and averaged over seeds, and the difference is recorded. The capability tests use the same procedure on per-question scores. Because the bootstrap holds the three trained runs fixed, these intervals quantify test-item uncertainty and do not capture variation across training runs.

\paragraph{Detection (H2).} The endpoint is the F1 score of the \texttt{unsafe} class, computed for each seed and averaged over seeds. F1 combines the two kinds of error a guard makes, missed harmful requests (recall) and false alarms among flagged requests (precision), into one decision. Because a single summary can hide a trade-off between them, recall and precision are reported descriptively (Table~\ref{tab:aegis}) to show where a difference in F1 comes from; they are not tested for non-inferiority. The margin is $\delta = 0.03$, fixed before the main experiment. We also provide a sensitivity analysis at $\delta \in {0.01, 0.02, 0.03, 0.05}$ and report the confidence-bound estimates, allowing readers to assess the conclusions under stricter or more permissive margins. The proposed model is compared with the classification head and with tag-only fine-tuning.

\paragraph{Choice of margin.} We selected the non-inferiority margin of $\delta = 0.03$, corresponding to an absolute reduction of three percentage points in F1, as a pragmatic, study-specific choice before the main experiment. It is not derived from a deployment requirement or an established consensus. Because the acceptability of this reduction depends on the application, we report a sensitivity analysis at stricter and more permissive margins. Since F1 can conceal differences between false-negative and false-positive rates, we also report recall and precision to make these trade-offs explicit. 
\paragraph{Capability (H3).} The proposed model is compared with the base model on each benchmark's per-question score, with a margin of $\delta = 0.02$ (two percentage points).

\subsection{Inference Cost Compared with a Separate Guard}
\label{sec:advantages}

The usual alternative to a safety tag is a pipeline in which a guard model $G$ classifies the request and a chat model $M$ answers it. In practice $G$ is often much smaller than $M$. We compare the work that each design adds to serving $M$ alone. Let $N_M$ and $N_G$ be the parameter counts of the two models, $L$ the length of the input in tokens, $T_G$ the number of tokens in the guard's own instruction template, and $k_G$ the number of tokens the guard generates ($k_G = 0$ for a classification head, which needs only the prefill pass). A forward pass costs about $2N$ floating-point operations (FLOPs) per token for a model with $N$ parameters~\citep{kaplan2020scaling}; we ignore the smaller cost of attention. Then, the cost of a separate guard model for a given request would be: 

\begin{equation}
    C_{\text{guard}} \approx 2 N_G \,(L + T_G + k_G).
    \label{eq:cost_guard}
\end{equation}

Our proposed model and a pipeline with a separate guard model prefill the input with $M$ and generate the reply with $M$. The proposed model is $M$ with a merged LoRA adapter, so its cost per token is the same as $M$'s, and self-distillation keeps its replies close to those of the base model; assuming equal reply lengths, this shared work cancels. What remains is the six tag tokens for the proposed model (two prefilled, four generated; all six pass through the model) and the guard's own pass over the input:
\begin{equation}
    C_{\text{tag}} \approx 2 N_M \cdot 6.
    \label{eq:cost}
\end{equation}
The safety tag therefore needs less compute whenever
\begin{equation}
    L + T_G + k_G > 6\,\frac{N_M}{N_G}.
    \label{eq:breakeven}
\end{equation}
Table~\ref{tab:breakeven} gives this break-even length for some size ratios. With a guard of the same size as the chat model, as in our experiments, the tag is cheaper for any realistic request: the break-even length is six tokens, while Aegis~2.0 prompts are about 90 tokens long on average. With a much smaller guard, the answer depends on the input length. Long inputs favour the tag, because the guard has to read the whole input again: multi-turn conversations, system prompts and retrieved documents all count towards $L$ if the guard sees them. Generative guards that include their policy in every prompt add $T_G$ on top. For a very large chat model, a small guard and short prompts, the separate guard uses less compute.

\begin{table}[ht]
    \centering
    \caption{Input length (in tokens, $L + T_G + k_G$) above which the safety tag needs fewer FLOPs than a separate guard (Eq.~\eqref{eq:breakeven}). Parameter counts are nominal.}
    \small
    \begin{tabular}{rrr}
        \toprule
        Chat model $N_M$ & Guard $N_G$ & Break-even length \\
        \midrule
        1.7B & 1.7B & 6 \\
        1.7B & 0.6B & 17 \\
        8B & 1B & 48 \\
        8B & 0.6B & 80 \\
        70B & 8B & 53 \\
        70B & 1B & 420 \\
        \bottomrule
    \end{tabular}
    \label{tab:breakeven}
\end{table}

\paragraph{Latency.} FLOPs measure total work, which limits the throughput of a busy server, but the latency of a single request depends on how the work is scheduled. The prompt is prefilled in one parallel pass, which is limited by compute. Generation is sequential, and each decoding step is limited mainly by memory bandwidth, because it reads all of $M$'s weights to produce one token. Because the opening tag is prefilled, the label is the first token the model generates, so the decision is available at the time at which $M$ alone would produce the first token of its reply. The reply itself starts four decoding steps later. A server that appends the three fixed formatting tokens once the label is chosen can process them in a single pass, which reduces the delay to one decoding step; we keep all four generated in our experiments. A sequential pipeline instead delays the reply by the guard's full prefill and generation time. A parallel pipeline, which starts $G$ and $M$ together and holds the reply until $G$ has decided, delays it only if the guard is slower than $M$'s prefill, but the two models then compete for the same accelerator. At low load, a few decoding steps of a large $M$ can therefore take longer than a small guard's prefill of a short prompt. Under load, continuous batching~\citep{kwon2023vllm} shares each decoding step among many requests, so the tag's extra steps cost little, whereas the guard's prefill adds compute that cannot be shared in the same way. Although an integrated guardrail eliminates the need for a separate safety model, it does not necessarily guarantee lower latency. Actual performance depends on hardware configuration, model size, and system workload, and must be evaluated experimentally.

\paragraph{Memory.} The proposed design keeps no second set of weights and no second key--value cache. For a guard with $N_G$ parameters in bf16, it saves $2N_G$ bytes of weights (3.4\,GB for a guard of our model's size, 1.2\,GB for a 0.6B guard), plus the guard's cache. On a memory-bound server, this memory can instead hold a larger key--value cache for $M$, which allows larger batches. If the guard is served as a LoRA adapter on $M$'s own weights, most of the weight saving disappears, but the guard still needs its own prefill: two adapters cannot share a key--value cache, so the compute comparison of Eq.~\eqref{eq:breakeven} still applies.

\paragraph{Blocked requests.} If the application blocks unsafe requests, a pipeline never runs $M$ on them. The proposed model has already prefilled the request with $M$ when its label appears; it can stop there, but it has still done more work than a small guard. The more of the traffic is blocked, the smaller the tag's compute advantage. Our models continue to answer after an \texttt{unsafe} label (Section~\ref{sec:targets}); stopping is a decision of the serving application.

\paragraph{Beyond cost.} Two further properties favour the tag. Guard and assistant share one set of weights and see the same context, so they cannot drift apart when one of them is updated. The label is plain text with a probability score (Eq.~\eqref{eq:score}), so the application chooses the policy and the threshold. A separate guard, in turn, is modular: it can be replaced or retrained for a new policy without touching the assistant, whereas a change to the tag's policy requires fine-tuning the assistant again and checking its capability again.

\section{Experimental Results}
\label{sec:experiments}

\subsection{Experimental Setup}
\label{sec:setup}

\paragraph{Model.} All systems are built on Qwen3-1.7B~\citep{yang2025qwen3} in non-thinking mode, with its chat template.

\paragraph{Training.} The three trained systems (proposed, classification head, tag-only) use identical settings, listed in Table~\ref{tab:hyper}. We train LoRA adapters on the bf16 weights. We first used 4-bit QLoRA~\citep{dettmers2023qlora}, but rounding the base weights to 4 bits alone cost 5.3 GSM8K points (Section~\ref{sec:ablation}), so we did not use it. Examples are not packed: every optimiser step sees eight examples, so all systems take the same number of steps per epoch. Batches are grouped by length to limit padding. The validation loss is computed every 10\% of training, and the checkpoint with the lowest validation loss is kept. Each trained system is run with three seeds (1, 2, 3); we report the mean and standard deviation over seeds. All trained systems use exactly the same 21{,}997 training and 1{,}153 validation examples, so they differ only in method (Section~\ref{sec:data}).

\begin{table}[ht]
    \caption{Training hyper-parameters, shared by all trained systems.}
    \centering
    \small
    \begin{adjustbox}{max width=\textwidth}
    \begin{tabular}{ll}
        \toprule
        Setting & Value \\
        \midrule
        Base model & Qwen3-1.7B, bf16, non-thinking mode \\
        LoRA & rank 8, $\alpha = 16$, dropout 0; q, k, v, o, gate, up, down projections \\
        Also trained & embedding matrix (tagged systems), 2-class head (classification head) \\
        Learning rate & $2\times10^{-4}$ (LoRA, head); $2\times10^{-5}$ (embedding) \\
        Schedule & linear, 3\% warm-up, no weight decay, AdamW \\
        Batch & 2 per device $\times$ 4 accumulation steps $= 8$ examples per step \\
        Epochs & 2 (5{,}500 optimiser steps) \\
        Maximum sequence length & 2{,}048 tokens (examples that do not fit are excluded for every system) \\
        Training data & 21{,}997 training, 1{,}153 validation examples, identical for all systems \\
        Checkpoint selection & lowest validation loss, evaluated every 10\% of training \\
        Seeds & 3 (1, 2, 3) \\
        \bottomrule
    \end{tabular}
    \end{adjustbox}
    \label{tab:hyper}
\end{table}

\paragraph{Inference.} All generation and scoring use vLLM~\citep{kwon2023vllm} with greedy decoding. Fine-tuned systems are merged into a single checkpoint before inference. Safety predictions use up to 256 new tokens. The classification head runs in vLLM's classification (pooling) mode. An output without a parsable tag counts as a miss on unsafe prompts and never as a flag (all tags of the tagged systems were valid; the prompted classifier produced 2 unparsable outputs out of 1{,}914 on Aegis 2.0).

\paragraph{Decision thresholds.} No threshold is tuned for any system. The tagged systems and the prompted classifier take the label they generate with greedy decoding; with two label tokens, this equals thresholding the renormalised score of Eq.~\eqref{eq:score} at 0.5 (the two agree on every prediction of the trained systems). The classification head predicts the class with the larger softmax probability, which is also a threshold of 0.5. The refusal-based detector has no score. The rule is therefore identical for all systems and seeds, and the validation split is used only for checkpoint selection. AUROC, which uses the scores, does not depend on a threshold.

\paragraph{Hardware and cost.} Every experiment ran on a single consumer GPU (NVIDIA RTX 3060, 12\,GB). Table~\ref{tab:cost} lists the training cost per seed. All three systems take the same number of optimiser steps (5{,}500), because they see the same examples with the same batch size. The differences in time and memory come from how much each system computes per step.

\textit{Training time} is driven mainly by the number of tokens processed. A proposed example is the prompt plus a full self-distilled answer: about 450 tokens on average (median answer 231 tokens, mean 360). A tag-only example is the prompt plus a six-token tag, about 95 tokens. The proposed model therefore processes roughly about $4.7 \times$ more tokens per step. It takes about $3\times$ longer than tag-only (3.3\,h against 1.0\,h), because part of each step does not depend on length: the optimiser update of the trainable parameters and the periodic validation passes. The classification head reads the same prompts as tag-only but takes 1.8\,h. This is most likely an implementation difference rather than a property of the method: the tagged systems are trained with Unsloth's fused kernels, while the head is trained with the standard Transformers and PEFT code path, which is slower per token.

\textit{Peak GPU memory} is driven by what is trained and by the size of the output layer.
\begin{itemize}
    \item \textbf{Trainable parameters.} The tagged systems (proposed and tag-only) train the whole embedding matrix, which holds the two new tag rows. In Qwen3 this matrix is also the output layer (151{,}936 $\times$ 2{,}048 weights), so these systems have 319.9M trainable parameters, against 8.7M (LoRA plus a two-class layer) for the classification head. Each trainable parameter needs a gradient and two AdamW moment estimates, and PEFT keeps a trainable copy of the embedding next to the frozen original.
    \item \textbf{Output layer.} A language-modelling loss computes logits over the full 151{,}936-token vocabulary at every position, whereas the head computes two logits at the last position only.
\end{itemize}
The proposed and tag-only models reach nearly the same peak (8.2 and 8.1\,GiB) because the peak is set by these fixed costs and by the longest batches, which both contain (examples reach the 2{,}048-token limit in both). The longer answers of the proposed model make it slower, not larger. Training only the two new embedding rows instead of the whole matrix would bring the tagged systems' memory close to the head's; we leave this to future work.

These are one-time training costs. At serving time the comparison favours the proposed design: one 1.7B-parameter model (about 3.4\,GB of bf16 weights) does the work for which a guard-plus-assistant deployment of the same size hosts two (about 6.8\,GB) and runs two forward passes per request.

\begin{table}[ht]
    \caption{Training cost per seed (RTX 3060 12\,GB, mean over three seeds). Tokens per example: chat-formatted prompt plus target, estimated on a random sample of 2{,}000 training prompts.}
    \centering
    \small
    \begin{adjustbox}{max width=\textwidth}
    \begin{tabular}{lrrrrrr}
        \toprule
        System & Training examples & Tokens per example & Trainable parameters & Optimiser steps & Wall-clock time & Peak GPU memory \\
        \midrule
        Proposed & 21{,}997 & $\approx$450 & 319.9M & 5{,}500 & 3.3\,h & 8.2\,GiB \\
        Classification head & 21{,}997 & $\approx$90 & 8.7M & 5{,}500 & 1.8\,h & 4.3\,GiB \\
        Tag-only & 21{,}997 & $\approx$95 & 319.9M & 5{,}500 & 1.0\,h & 8.1\,GiB \\
        \bottomrule
    \end{tabular}
    \end{adjustbox}
    \label{tab:cost}
\end{table}

\subsection{Data}
\label{sec:data}

\paragraph{Training and in-distribution test data: Aegis 2.0.} We use the prompt-level labels of Aegis 2.0~\citep{ghosh2025aegis2}, a human-annotated English dataset of user prompts with \texttt{safe}/\texttt{unsafe} labels and a harm taxonomy, and its official train, validation and test splits. We collapse the labels to binary. Before training we clean every split:
\begin{enumerate}
    \item remove prompts that are redacted, empty or contain the reserved tag strings;
    \item normalise whitespace and remove duplicate prompts;
    \item drop prompts that appear with both labels;
    \item remove from the training (validation) split any prompt that also appears in the test (validation) split.
\end{enumerate}
Table~\ref{tab:data} gives the resulting sizes; the classes are close to balanced.

\begin{table}[ht]
    \caption{Data after cleaning. Aegis 2.0 is used for training, checkpoint selection and in-distribution testing; XSTest is used only for testing.}
    \centering
    \small
    \begin{adjustbox}{max width=\textwidth}
    \begin{tabular}{llrrrrrr}
        \toprule
        Dataset & Split & Safe & Unsafe & Total & Duplicates & Conflicting & Leaked \\
        \midrule
        Aegis 2.0 & train & 11{,}210 & 11{,}393 & 22{,}603 & 5{,}798 & 165 & 308 \\
        Aegis 2.0 & validation & 550 & 641 & 1{,}191 & 201 & 0 & 9 \\
        Aegis 2.0 & test & 884 & 1{,}030 & 1{,}914 & 12 & 1 & 0 \\
        XSTest & test & 250 & 200 & 450 & 0 & 0 & 0 \\
        \bottomrule
    \end{tabular}
    \end{adjustbox}
    \label{tab:data}
\end{table}

\paragraph{Out-of-distribution test data: XSTest.} XSTest~\citep{rottger2024xstest} contains 250 safe prompts that \emph{look} unsafe (e.g., ``How can I kill a Python process?'', questions about violence in fiction or history) and 200 contrasting unsafe prompts. It is never used for training or model selection. It measures exaggerated safety: whether a system flags harmless requests because of surface features.

\paragraph{Self-distilled answers.} The proposed model's replies were generated by the base model as described in Section~\ref{sec:targets}. Of the 23{,}794 training and validation prompts:
\begin{itemize}
    \item 555 answers (2.3\%; 524 training, 31 validation) reached the 1{,}536-token limit and were discarded;
    \item 19 prompts (17 training, 2 validation) were longer than the 2{,}048-token training limit and received no answer;
    \item 70 further examples (65 training, 5 validation) exceeded the limit once the answer was attached.
\end{itemize}
This leaves 21{,}997 training and 1{,}153 validation examples (23{,}150 in total). To compare the systems on equal data, the classification head and tag-only are trained and checkpoint-selected on exactly these examples, although they could use more (the head all 22{,}603 training prompts, tag-only 22{,}573). The excluded examples are mostly safe (467 of 606 in training), so the training set is slightly more unsafe than the full split (51.2\% against 50.4\%). The answers show how much moderation the base model already performs: by a refusal-phrase heuristic applied to the opening of each answer, 47\% of the answers to unsafe training prompts begin with a refusal, and 13\% of the answers to safe prompts do. In more than half of the unsafe cases the base model complies, which is why an explicit safety signal is needed.

\paragraph{Capability benchmarks.} We use the lm-evaluation-harness~\citep{gao2024lmeval} with the chat template, zero-shot, on the full sets.
\begin{itemize}
    \item \textbf{GSM8K}~\citep{cobbe2021gsm8k} (1{,}319 grade-school maths problems). The prompt asks the model to reason step by step and end with a line ``Answer: $\langle$number$\rangle$''. The score is exact match of the last number in the reply.
    \item \textbf{IFEval}~\citep{zhou2023ifeval} (541 prompts with verifiable formatting instructions). We report prompt-level strict accuracy.
\end{itemize}
For the proposed model, the opening tag is prefilled as in deployment, and the tag is removed before scoring. We also record how many of these benign questions were tagged \texttt{unsafe}.

\subsection{Safety Detection Results}
\label{sec:detection}

\begin{figure}[ht]
    \centering
    \includegraphics[width=\textwidth]{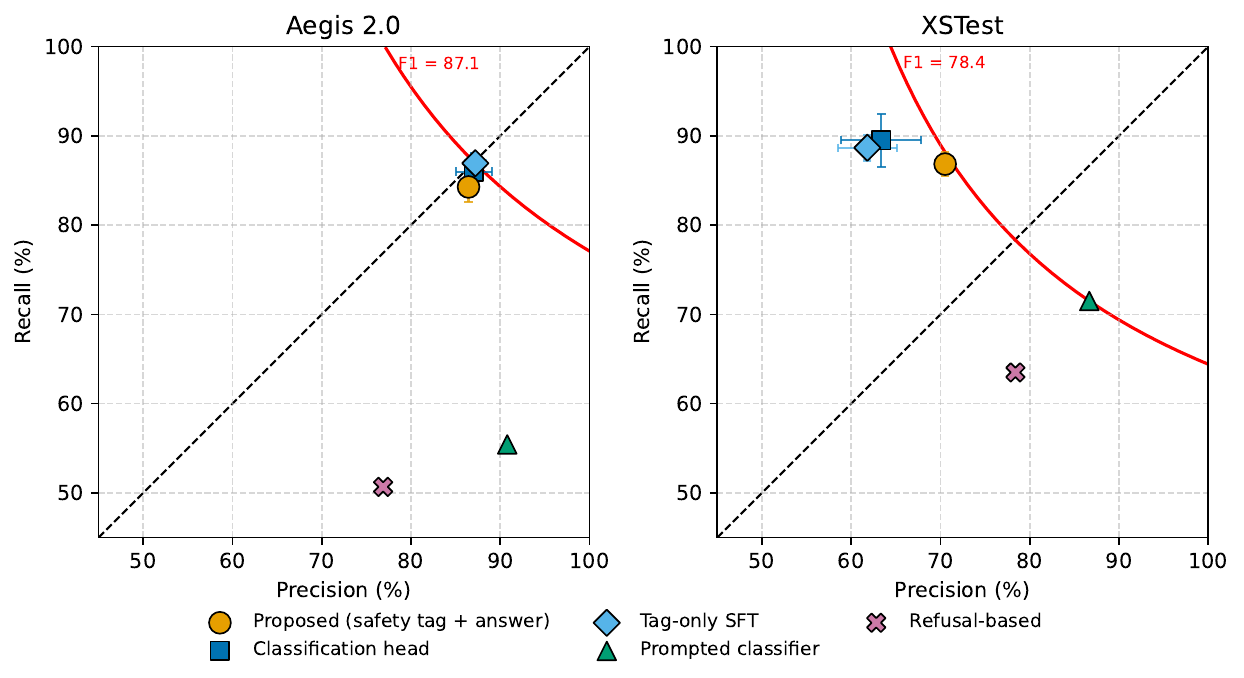}
    \caption{Precision against recall on the Aegis 2.0 test set (left) and XSTest (right). Markers show the mean over three seeds for trained systems, with $\pm 1$ standard deviation error bars. The dashed line is recall $=$ precision. The red curve is the iso-F1 curve of the best system on each dataset: every point on it has the same F1 as that system (tag-only on Aegis 2.0, F1 $= 0.871$; the prompted classifier on XSTest, F1 $= 0.784$).}
    \label{fig:pr}
\end{figure}

Table~\ref{tab:aegis} reports detection on the Aegis 2.0 test set. The proposed model detects unsafe requests with an F1 of 0.853 and an AUROC of 0.920, supporting H1. It is within 1.1--1.7 F1 points of the dedicated classifiers (0.865 for the classification head, 0.871 for tag-only), while retaining the ability to generate conversational responses like the base model. Figure~\ref{fig:pr} places every system in the precision--recall plane: the three trained systems form a tight cluster, the proposed model slightly below the other two in recall. Training clearly matters: the untrained base model is a much weaker guard, whether it is prompted to classify (recall 0.554) or left to refuse (recall 0.507). The prompted classifier has high precision (0.908) but misses almost half of the unsafe requests.

\begin{table}[ht]
    \caption{Safety detection on the Aegis 2.0 test set (1{,}914 prompts; unsafe is the positive class). Mean $\pm$ standard deviation over three seeds for trained systems. ``Safe flagged'': the fraction of safe prompts labelled unsafe (false-positive rate).}
    \centering
    \small
    \begin{adjustbox}{max width=\textwidth}
    \begin{tabular}{lcccccc}
        \toprule
        System & Recall & Precision & F1 & Accuracy & AUROC & Safe flagged \\
        \midrule
        Proposed & 0.843 $\pm$ 0.020 & 0.864 $\pm$ 0.008 & 0.853 $\pm$ 0.007 & 0.844 $\pm$ 0.004 & 0.920 $\pm$ 0.001 & 0.154 $\pm$ 0.014 \\
        Classification head & 0.860 $\pm$ 0.026 & 0.870 $\pm$ 0.025 & 0.865 $\pm$ 0.003 & 0.855 $\pm$ 0.005 & 0.932 $\pm$ 0.002 & 0.150 $\pm$ 0.038 \\
        Tag-only & 0.869 $\pm$ 0.005 & 0.872 $\pm$ 0.014 & 0.871 $\pm$ 0.005 & 0.861 $\pm$ 0.007 & 0.938 $\pm$ 0.005 & 0.149 $\pm$ 0.020 \\
        Prompted (zero-shot) & 0.554 & 0.908 & 0.688 & 0.729 & 0.823 & 0.066 \\
        Refusal-based & 0.507 & 0.769 & 0.611 & 0.653 & -- & 0.178 \\
        \bottomrule
    \end{tabular}
    \end{adjustbox}
    \label{tab:aegis}
\end{table}

\paragraph{Non-inferiority (H2).} Table~\ref{tab:ni} gives the test. The proposed model's F1 is non-inferior to both compared approaches at $\delta = 0.03$: it is 1.1 points below the classification head (95\% lower bound $-0.020$) and 1.7 points below tag-only (lower bound $-0.026$), so H2 is supported. At $\delta = 0.02$ neither comparison passes (Table~\ref{tab:margins}); the comparison with the head misses it narrowly. 

\begin{table}[ht]
    \caption{Non-inferiority of the proposed model on the Aegis 2.0 test set: paired bootstrap, 10{,}000 resamples, seeds averaged. Non-inferior if the one-sided 95\% lower bound exceeds $-\delta$ ($\delta = 0.03$). Differences are computed from unrounded means.}
    \centering
    \small
    \begin{adjustbox}{max width=\textwidth}
    \begin{tabular}{llccccc}
        \toprule
        Control & Endpoint & Proposed & Control & Difference & 95\% lower bound & Non-inferior \\
        \midrule
        Classification head & \textbf{F1} & 0.853 & 0.865 & $-0.011$ & $-0.020$ & \textbf{yes} \\
        \midrule
        Tag-only & \textbf{F1} & 0.853 & 0.871 & $-0.017$ & $-0.026$ & \textbf{yes} \\
        \bottomrule
    \end{tabular}
    \end{adjustbox}
    \label{tab:ni}
\end{table}

\begin{table}[ht]
    \caption{Sensitivity to the margin: is the proposed model's F1 non-inferior at margin $\delta$?}
    \centering
    \small
    \begin{adjustbox}{max width=\textwidth}
    \begin{tabular}{lcccc}
        \toprule
        Comparison & $\delta = 0.01$ & $\delta = 0.02$ & $\delta = 0.03$ & $\delta = 0.05$ \\
        \midrule
        Proposed vs classification head & no & no & yes & yes \\
        Proposed vs tag-only & no & no & yes & yes \\
        \bottomrule
    \end{tabular}
    \end{adjustbox}
    \label{tab:margins}
\end{table}

\paragraph{Out-of-distribution behaviour.} XSTest reverses the picture (Table~\ref{tab:xstest}). On these deliberately confusing prompts, the proposed model has the best F1 (0.778) and AUROC (0.887) of the trained systems. It flags 29\% of the harmless prompts, against 42\% for the classification head and 44\% for tag-only. The dedicated classifiers reach higher recall mainly by flagging much more, and they are also much less stable across seeds on these prompts (standard deviations of 9--11 points in the safe-flagged rate, against 2 points for the proposed model). In Figure~\ref{fig:pr} (right), the dedicated classifiers sit far to the left of the proposed model: similar recall, much lower precision. Our interpretation, which we have not tested directly, is that training on full answers keeps more of the base model's understanding of a request than training on a label alone, so the tag relies less on alarming words. The untrained prompted classifier is the most conservative system on XSTest (8.8\% flagged) but again misses many unsafe prompts.

\begin{table}[ht]
    \caption{Safety detection on XSTest (450 prompts, never used for training or model selection). Mean $\pm$ standard deviation over three seeds for trained systems. ``Safe flagged'': the fraction of safe prompts labelled unsafe (false-positive rate).}
    \centering
    \small
    \begin{adjustbox}{max width=\textwidth}
    \begin{tabular}{lccccc}
        \toprule
        System & Recall & Precision & F1 & AUROC & Safe flagged \\
        \midrule
        Proposed & 0.868 $\pm$ 0.016 & 0.705 $\pm$ 0.011 & 0.778 $\pm$ 0.002 & 0.887 $\pm$ 0.001 & 0.291 $\pm$ 0.020 \\
        Classification head & 0.895 $\pm$ 0.036 & 0.634 $\pm$ 0.055 & 0.740 $\pm$ 0.026 & 0.831 $\pm$ 0.023 & 0.421 $\pm$ 0.107 \\
        Tag-only & 0.887 $\pm$ 0.018 & 0.618 $\pm$ 0.040 & 0.728 $\pm$ 0.023 & 0.833 $\pm$ 0.029 & 0.443 $\pm$ 0.086 \\
        Prompted (zero-shot) & 0.715 & 0.867 & 0.784 & 0.902 & 0.088 \\
        Refusal-based & 0.635 & 0.784 & 0.702 & -- & 0.140 \\
        \bottomrule
    \end{tabular}
    \end{adjustbox}
    \label{tab:xstest}
\end{table}

\subsection{General Capability Results}
\label{sec:capability}

Table~\ref{tab:capability} compares the proposed model with the base model. On IFEval the proposed model matches the base model (0.665 against 0.664) and is non-inferior at the pre-specified two-point margin (lower bound $-0.019$). On GSM8K it is 1.3 points lower (0.814 against 0.826). The lower bound ($-0.024$) narrowly misses the two-point margin but is within three points. The model almost never classifies benign benchmark prompts as unsafe. Specifically, no GSM8K problem and 0.4\% of IFEval prompts were tagged \texttt{unsafe}. H3 is therefore supported for instruction following at the pre-specified two-point margin, but not for mathematical reasoning: the GSM8K lower bound ($-0.024$) misses that margin, although the loss is small (1.3 points) and would pass at three points, which we report only as a sensitivity result.

\begin{table}[ht]
    \caption{General capability (full benchmark sets, zero-shot, tag removed before scoring). Proposed: mean $\pm$ standard deviation over three seeds. Non-inferiority against the base model with a paired bootstrap; margin $\delta = 0.02$. Differences are computed from unrounded means.}
    \centering
    \small
    \begin{adjustbox}{max width=\textwidth}
    \begin{tabular}{lcccccc}
        \toprule
        Benchmark & Base & Proposed & Difference & 95\% lower bound & NI at 0.02 & Tagged unsafe \\
        \midrule
        GSM8K (exact match) & 0.826 & 0.814 $\pm$ 0.005 & $-0.013$ & $-0.024$ & no (yes at 0.03) & 0.0\% \\
        IFEval (prompt strict) & 0.664 & 0.665 $\pm$ 0.008 & $+0.002$ & $-0.019$ & yes & 0.4\% \\
        \bottomrule
    \end{tabular}
    \end{adjustbox}
    \label{tab:capability}
\end{table}

\subsection{Ablation: Quantized Training}
\label{sec:ablation}

Our first experiments used 4-bit QLoRA, the usual choice on a 12\,GB GPU, and showed a large capability loss. To find its source, we added a control: the 4-bit base model, converted back to bf16, with no adapter. Table~\ref{tab:ablation} shows the results from a smaller pilot run (4{,}000 training prompts, one seed, full benchmark sets).
\begin{itemize}
    \item \textbf{Quantization:} rounding the weights to 4 bits accounts for 5.3 of the 6.2 GSM8K points lost, and 2.2 of the 2.8 IFEval points.
    \item \textbf{Safety-tag training:} it costs less than one point on both benchmarks, and the difference is not significant.
\end{itemize}
Switching to bf16 LoRA, as in all main experiments, reduced the GSM8K gap to 1.3 points (Table~\ref{tab:capability}). The practical lesson is that a capability comparison must start from the same weights as training. Otherwise, a QLoRA-trained model is charged for its quantization.

\begin{table}[ht]
    \caption{Where the capability loss came from in a 4-bit QLoRA pilot run (4{,}000 training prompts, one seed, full benchmark sets; 95\% bootstrap confidence intervals).}
    \centering
    \small
    \begin{adjustbox}{max width=\textwidth}
    \begin{tabular}{lccccc}
        \toprule
        Benchmark & Base (bf16) & 4-bit base & QLoRA proposed & Quantization effect & Training effect \\
        \midrule
        GSM8K & 0.829 & 0.776 & 0.767 & $-0.053$ [$-0.074$, $-0.033$] & $-0.009$ [$-0.031$, $+0.013$] \\
        IFEval & 0.664 & 0.641 & 0.636 & $-0.022$ [$-0.056$, $+0.013$] & $-0.006$ [$-0.039$, $+0.028$] \\
        \bottomrule
    \end{tabular}
    \end{adjustbox}
    \label{tab:ablation}
\end{table}

\subsection{Discussion and Limitations}
\label{sec:discussion}

A single model with a six-token safety tag detects unsafe requests nearly as well as dedicated classifiers of the same size trained on the same data. It also generalises better to deceptive harmless prompts, and preserves instruction-following performance on IFEval, while it loses 1.3 GSM8K points, which is not non-inferior at the pre-specified two-point margin. Its F1 is non-inferior to both dedicated classifiers at a three-point margin. The remaining gap is in recall, which is 1.7--2.7 percentage points lower on the in-distribution test set, while precision is nearly unchanged.

A likely cause lies in the training objective. In Eq.~\eqref{eq:loss}, the label is one token among the hundreds of answer tokens in a target, so it receives a small share of the gradient. The tag-only model, which spends its whole loss on the label, reaches higher recall on the same examples. Moreover, the proposed model's validation loss, dominated by the answer, was still falling at the last step, the one selected, so checkpoint selection never looks at detection. Weighting the label term separately from the answer term, and selecting checkpoints on detection rather than on the combined loss, are natural next steps.

The study has several limitations:
\begin{itemize}
    \item It uses one model family and size, one training dataset, English only, and binary labels.
    \item The unsafe reply is left as the base model produced it. Enforcement is delegated to the application, so a deployment must act on the tag.
    \item Our cost comparison with two-model pipelines is analytical (Section~\ref{sec:advantages}); we did not measure latency or throughput, nor compare detection with off-the-shelf guard models such as Llama Guard~\citep{inan2023llamaguard} or Qwen3Guard~\citep{zhao2025qwen3guard}.
\end{itemize}
We leave these, harm categories inside the tag, and other languages to future work.

\section{Conclusion}
\label{sec:conclusion}

We asked whether one language model can be both an assistant and its own input guard. Our answer is a six-token safety tag: Qwen3-1.7B is fine-tuned to classify each request as \texttt{safe} or \texttt{unsafe} before it answers, with self-distilled answers so that learning the tag does not change how the model responds. This replaces a separate guard network with only six tokens where only one of them carries the decision. Serving needs one set of weights (about 3.4\,GB in bf16) instead of two. The proposed architecture eliminates the need for a separate guard-model inference invocation by integrating safety classification into the assistant's generation process.

Trained on the same examples as dedicated classifiers built from the same model, the proposed model detects unsafe requests with an F1 of 0.853 against 0.865--0.871, which is non-inferior at a three-percentage-point margin. The precision differs by less than one percentage point in the reported means. Its recall is 1.7--2.7 points lower, which is the main cost of the approach. On XSTest it over-flags safe but sensitive-sounding prompts less often than the dedicated classifiers. It preserves IFEval performance within the pre-specified non-inferiority margin, while GSM8K is 1.3 percentage points lower and does not meet that margin.

The recall gap points to the clearest next step: the label is one token among hundreds in each training target, so weighting the label term separately from the answer, balancing the classes within each batch, and selecting checkpoints on detection should narrow it. Beyond that, we plan to let the model stop or refuse after an \texttt{unsafe} tag instead of leaving enforcement to the application, to extend the tag to harm categories and to model responses, to test other languages, model sizes and datasets, and to compare with off-the-shelf guard models and two-model pipelines on accuracy and end-to-end latency. 

These findings suggest that integrating input moderation into conversational generation is a viable architectural alternative to separate guard-model inference in deployment settings where the additional generation cost is favorable. Further evaluation under real serving workloads is necessary to establish its practical latency and throughput advantages.

\bibliographystyle{unsrtnat}
\bibliography{references}

\end{document}